\documentclass[10pt,twocolumn,letterpaper]{article}
\usepackage[T1]{fontenc} 
\PassOptionsToPackage{table}{xcolor}
\usepackage{cvpr}
\def\confName{CVPR}
\def\confYear{2027}

\usepackage{amsmath,amsfonts,bm}

\def\eqref#1{equation~\ref{#1}}

\def\1{\bm{1}}

\DeclareMathAlphabet{\mathsfit}{\encodingdefault}{\sfdefault}{m}{sl}
\SetMathAlphabet{\mathsfit}{bold}{\encodingdefault}{\sfdefault}{bx}{n}

\definecolor{cvprblue}{rgb}{0.21,0.49,0.74}
\definecolor{citecolor}{HTML}{0071bc}
\usepackage[breaklinks,colorlinks,allcolors=cvprblue,
  pdftitle={AdaVGGT: Self-Supervised Test-Time Adaptation of VGGT},
  pdfauthor={Yao Shan, Xingyu Chen, Yuliang Xiu, Naiyan Wang}]{hyperref}

\usepackage{xspace}        
\usepackage{placeins}      
\usepackage{graphicx}      
\usepackage{booktabs}      
\usepackage{wrapfig}       
\usepackage{array}         
\usepackage{multirow}      
\usepackage{tabularx}      
\usepackage{url}
\usepackage{amsmath,amssymb}
\usepackage{newunicodechar}
\newunicodechar{—}{\textemdash} 
\usepackage{subcaption}
\usepackage{enumitem}      

\usepackage{xcolor}
\usepackage{colortbl}

\usepackage{tikz}

\usepackage{minitoc}

\usepackage[capitalize]{cleveref}
\crefname{section}{Sec.}{Secs.}
\Crefname{section}{Section}{Sections}
\Crefname{table}{Table}{Tables}
\crefname{table}{Tab.}{Tabs.}
\crefname{figure}{Fig.}{Figs.}
\Crefname{figure}{Figure}{Figures}
\crefname{equation}{Eq.}{Eqs.}
\Crefname{equation}{Equation}{Equations}

\newsavebox{\fitbox}
\newcommand{\fittab}[1]{%
  \sbox{\fitbox}{#1}%
  \ifdim\wd\fitbox>\linewidth
    \resizebox{\linewidth}{!}{\usebox{\fitbox}}%
  \else
    \usebox{\fitbox}%
  \fi}

\definecolor{GreenColor}{rgb}{0.137,0.573,0.565}
\definecolor{ForestGreen}{rgb}{0.13,0.55,0.13}
\definecolor{Red}{rgb}{0.80,0.10,0.10}
\definecolor{DeltaColor}{rgb}{0.039,0.73,0.71}
\definecolor{SigmaColor}{rgb}{0.98,0.45,0.0}
\definecolor{AlphaColor}{rgb}{0,0,0.8}
\definecolor{BetaColor}{rgb}{0.8,0,0.8}
\definecolor{GammaColor}{rgb}{0.514,0.34,0.224}
\definecolor{EpsilonColor}{rgb}{0.353,0.725,0.906}
\definecolor{PurpleColor}{HTML}{9839ff}
\definecolor{RedColor}{rgb}{0.949,0.275,0.224}

\definecolor{vggtblue}{HTML}{1f77b4}   
\definecolor{oursdig}{HTML}{e377c2}    
\definecolor{carryblue}{HTML}{1f77b4}  
\definecolor{resetred}{HTML}{d62728}   
\definecolor{skygray}{HTML}{9e9e9e}    
\definecolor{automaskorange}{HTML}{f5a623} 
\definecolor{scoutlierpink}{HTML}{e377c2}  

\providecommand{\safeincludegraphics}[2][]{%
  \IfFileExists{#2}{\includegraphics[#1]{#2}}{%
    \fbox{\parbox[c][0.19\textheight][c]{0.92\linewidth}{\centering
      Missing figure asset\\[-0.2em]
      {\scriptsize\ttfamily\detokenize{#2}}}}}}

\newcommand{\suppl}{\textcolor{magenta}{\emph{Sup.Mat.}}\xspace}

\newcommand{\papername}{AdaVGGT\xspace}

\newcommand{\longtitle}{Self-Supervised Test-Time Adaptation of VGGT\xspace}

\title{\papername: \longtitle}
\author{%
Yao Shan\textsuperscript{1,3} \quad
Xingyu Chen\textsuperscript{2} \quad
Yuliang Xiu\textsuperscript{2,3} \quad
Naiyan Wang\textsuperscript{3}\\
\textsuperscript{1}Beihang University \quad
\textsuperscript{2}Westlake University \quad
\textsuperscript{3}Partica.ai\\
{\normalsize\url{https://shaoyaoqw.github.io/AdaVGGT/}}%
}

\definecolor{GreenColor}{rgb}{0.137,0.573,0.565}
\definecolor{ForestGreen}{rgb}{0.13,0.55,0.13}
\definecolor{Red}{rgb}{0.80,0.10,0.10} 
\definecolor{DeltaColor}{rgb}{0.039,0.73,0.71}
\definecolor{SigmaColor}{rgb}{0.98,0.45,0.0}
\definecolor{AlphaColor}{rgb}{0,0,0.8}
\definecolor{BetaColor}{rgb}{0.8,0,0.8}
\definecolor{GammaColor}{rgb}{0.514,0.34,0.224}
\definecolor{EpsilonColor}{rgb}{0.353,0.725,0.906}
\definecolor{PurpleColor}{HTML}{9839ff}
\definecolor{RedColor}{rgb}{0.949,0.275, 0.224}
\definecolor{citecolor}{HTML}{0071bc}
\definecolor{CarryBlue}{RGB}{76,114,176}
\definecolor{ResetRed}{RGB}{196,78,82}
\definecolor{grey}{RGB}{127,127,127}

\begin{document}

\doparttoc               
\faketableofcontents     

\twocolumn[{
  \csname @maketitle\endcsname
\noindent\begin{minipage}{\textwidth}
  \centering
  \includegraphics[width=0.85\linewidth]{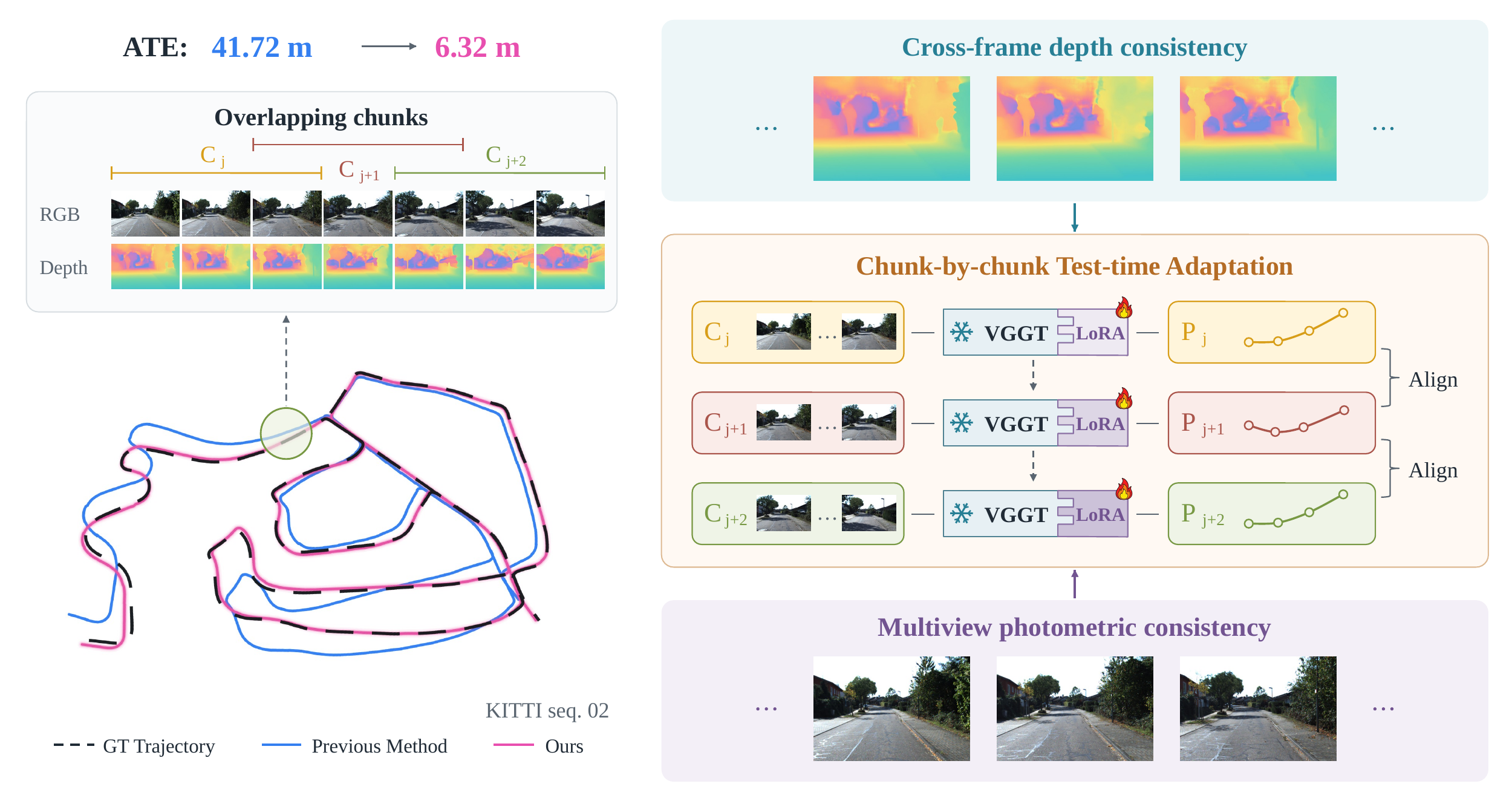}
  \captionsetup{type=figure}
  \captionof{figure}{\textbf{Self-supervised online test-time adaptation for video 3D reconstruction.} Left: Estimated trajectories on KITTI Seq.~02 for raw VGGT (\textcolor{vggtblue}{blue}) and \papername\ (\textcolor{oursdig}{pink}) against ground truth (dashed); ATE drops from $\textcolor{vggtblue}{41.72}$\,m to $\textcolor{oursdig}{6.32}$\,m. The top panel shows overlapping temporal chunks ($\mathcal{C}_j, \mathcal{C}_{j+1}, \mathcal{C}_{j+2}$). Right: Low-rank adapters on depth and camera heads are optimized online via photometric and depth consistency, with adapter weights and optimizer states propagated across chunks.}
  \label{fig:teaser}
\end{minipage}

  \par\vspace{10pt} 
}]
\begingroup
  \renewcommand{\endabstract}{\par}
  \begin{abstract}
Feed-forward geometry models reconstruct 3D scenes in a single pass, yet their fixed parameters cannot adapt to the video being processed, allowing scene-specific errors to persist and accumulate over long sequences. Traditional per-scene optimization refines camera poses and scene geometry by enforcing consistency across observed frames, but typically relies on hand-crafted geometric constraints and careful initialization, with substantial iterative computation. We combine pretrained geometric knowledge with scene-specific refinement through \papername, a self-supervised method for online test-time adaptation. With the VGGT backbone frozen, we jointly optimize lightweight low-rank adaptation (LoRA) parameters in its depth and camera pose heads during inference. Adaptation is supervised directly by the input video through multi-view photometric reprojection and cross-frame depth consistency, requiring no additional offline training, auxiliary datasets, or external optical flow. For long videos, we process overlapping temporal chunks in chronological order, carrying the adapted parameters and optimizer momentum forward from one chunk to the next. Across five real-world and synthetic video benchmarks spanning outdoor, driving, and indoor scenes, \papername\ consistently improves camera tracking and depth estimation over the unadapted foundation model. On KITTI Odometry, it reduces VGGT's mean tracking error from $18.09$\,m to $6.15$\,m---a $66\%$ reduction---and outperforms both classical vSLAM baselines and existing test-time optimization methods. These results demonstrate that adapting pretrained geometry models through scene-specific self-supervision improves the accuracy and consistency of video-based 3D reconstruction. Code is available at \url{https://github.com/shaoyaoqw/AdaVGGT}.
\end{abstract}

\endgroup
\clearpage 
\section{Introduction}

\begin{figure*}[tbp]
  \centering
  \includegraphics[width=0.9\textwidth,trim=1.5pt 1.5pt 1.5pt 1.5pt,clip]{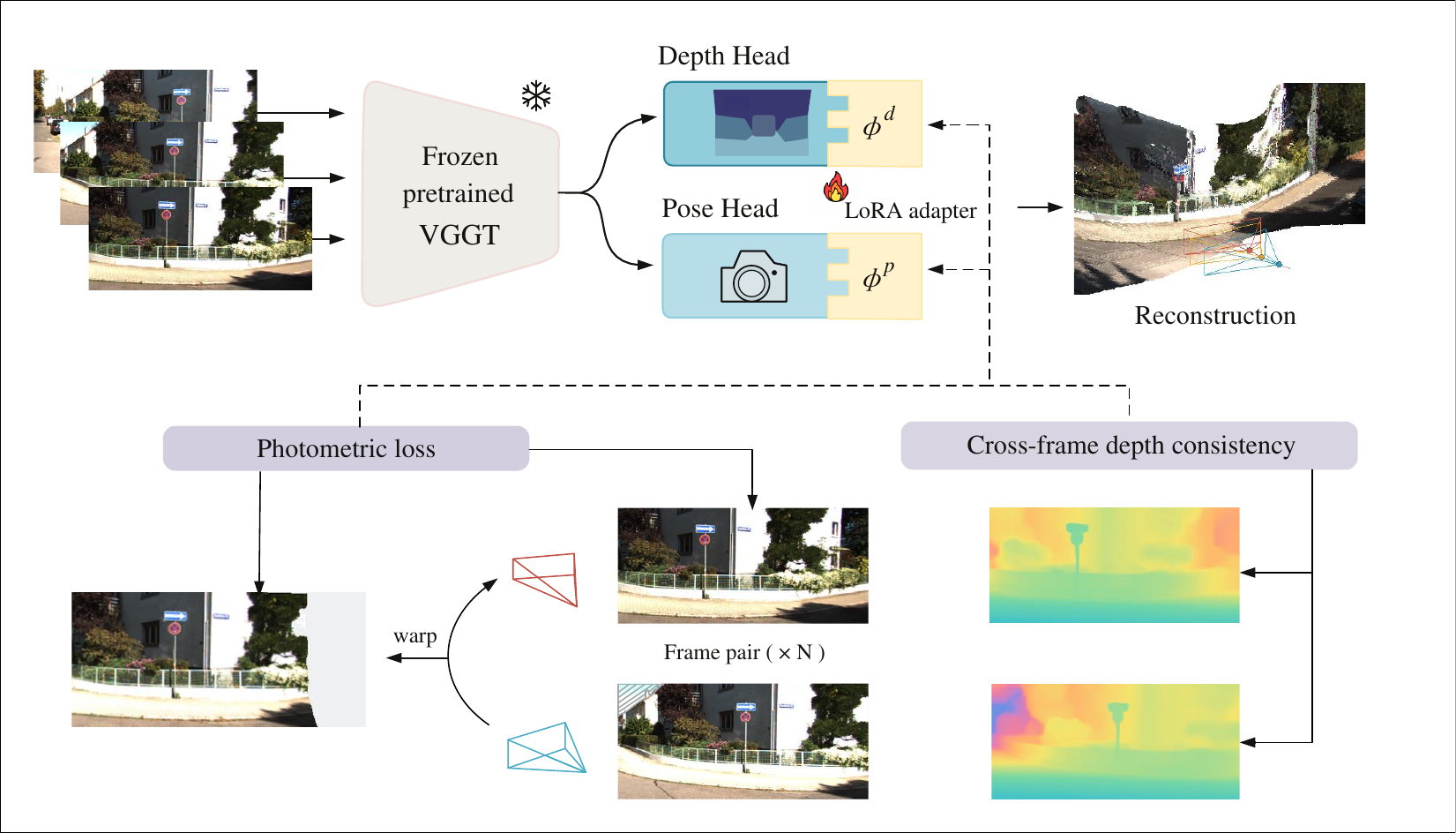}
  \caption{\textbf{Overview of \papername adaptation framework.} Given video frames and camera intrinsics, the frozen backbone extracts features once. Predicted depth and camera poses warp source views into target frames. Composite validity masks filter out unreliable regions, and the resulting photometric and depth-consistency residuals jointly update low-rank adapters on both prediction heads.}
  \label{fig:pipeline}
\end{figure*}

Reconstructing 3D scene and camera trajectories from video is a central problem in computer vision. Existing approaches generally follow two distinct paradigms: per-scene optimization and feed-forward prediction. Per-scene optimization methods~\citep{orbslam,droidslam} follow an analysis-by-synthesis strategy, iteratively refining scene pointclouds and camera poses until they explain the observations. While accurate and scene-adaptive, they require heavy computation and lack general priors. In contrast, recent feed-forward models~\citep{vggt,dust3r,cut3r} predict geometry in a single forward pass. They provide strong geometric priors and high-quality initial reconstructions. With frozen deployment weights, these models cannot adapt to specific scenes or resolve pixel-level geometric errors across frames.

These complementary strengths motivate adapting a pretrained geometry model to the video it reconstructs. The model provides a strong geometric initialization, while visual cues from the video supervise scene-specific refinement without ground-truth labels. Unlike prior-guided adaptation~\citep{tco}, self-distillation~\citep{freegeometry}, or normalization tuning~\citep{vggtalign}, we learn geometric corrections that accumulate as the video progresses, allowing adaptation on earlier frames to improve reconstruction of later ones.


Built upon VGGT~\citep{vggt}, we propose \papername, an online test-time adaptation method for video 3D reconstruction. We freeze VGGT's base weights and learn low-rank (LoRA) corrections~\citep{lora} on its depth and camera heads directly during inference. Moreover, adaptation relies entirely on the current video observations without auxiliary training stages or offline adaptation datasets. Using calibrated camera intrinsics, we jointly optimize these corrections with \emph{multi-view photometric reprojection} and \emph{cross-frame depth consistency}. To process long videos online, adaptation operates on overlapping temporal chunks. Each chunk inherits the LoRA weights and Adam optimizer state from its predecessor, allowing learned corrections on earlier frames to assist later predictions. The entire process requires only the input video, without external optical flow or geometry annotations. \Cref{fig:teaser,fig:pipeline} illustrate the core idea and pipeline.

We evaluate \papername\ across five benchmarks spanning outdoor driving, synthetic environments, and indoor capture: KITTI Odometry, VKITTI2, KITTI Depth, ScanNet++, and 7Scenes. \papername\ consistently improves camera poses and median-scaled depth over raw VGGT. On KITTI Odometry, it cuts mean post-loop ATE from $18.09$\,m to $6.15$\,m, a $66\%$ error reduction, outperforming the strongest classical vSLAM baseline (ORB-SLAM3, $16.30$\,m) and learning-based test-time adaptation methods like VGGT-Align ($19.99$\,m). Ablations show that carrying both adapter parameters and optimizer state is critical for compounding gains along the video.

Our main contributions are twofold:

\textbf{Formulation.} We formulate online test-time adaptation for feed-forward geometry models. Low-rank head corrections on rolling video chunks preserve pretrained priors while adapting to scene-specific observations.

\textbf{Consistent gains across benchmarks.} We demonstrate that self-supervised photometric and depth consistency signals yield substantial improvements in both camera tracking and depth estimation across five public datasets, exhibiting clear test-time scaling behavior.


\section{Related Work}

\paragraph{Per-scene geometric optimization.}
Classical systems estimate scene geometry by fitting parameters to observed images, using direct photometric alignment~\citep{dso} or sparse feature correspondences with reprojection error~\citep{orbslam,colmap}. Learned approaches follow a similar structure: CodeSLAM~\citep{codeslam} and BA-Net~\citep{banet} optimize compact depth codes or basis coefficients alongside camera poses, whereas DROID-SLAM~\citep{droidslam} and MegaSaM~\citep{megasam} embed learned updates within dense bundle adjustment. In these methods, test-time optimization refines only scene-specific variables while keeping the network weights frozen. We instead adapt the predictor so geometric corrections learned on earlier frames generalize to later ones.

\paragraph{Feed-forward geometry and long-video reconstruction.}
DUSt3R~\citep{dust3r} and MASt3R~\citep{mast3r} regress dense pointmaps from image pairs. VGGT~\citep{vggt} and \(\pi^3\)~\citep{pi3} extend feed-forward prediction to multi-view sequences, jointly estimating depth and camera poses. To process long videos, VGGT-Long~\citep{vggtlong} aligns overlapping chunks using loop constraints, while CUT3R~\citep{cut3r} and StreamVGGT~\citep{streamvggt} track history through recurrent states or cached features. These methods provide strong geometric priors across scenes, yet their parameters remain fixed at deployment. \papername\ preserves this feed-forward initialization and adapts the predictor directly on the test video. 

\paragraph{Test-time learning of geometric context.}
Recent reconstruction methods update internal model representations at inference to retain scene context. TTT3R~\citep{ttt3r} introduces confidence-guided updates to a recurrent state without extra training. Other approaches, including LoGeR~\citep{loger}, ZipMap~\citep{zipmap}, and Scal3R~\citep{scal3r} train fast-weight memory architectures offline and update memory states at test time using feature association. These updates adjust how context is stored and retrieved rather than refining geometric prediction heads. We instead update prediction heads using output-level photometric and depth-consistency residuals.

\paragraph{Test-time adaptation of geometry predictors.}
Self-supervised photometric view synthesis and cross-frame depth consistency were originally developed for offline training of depth and ego-motion networks~\citep{sfmlearner,monodepth2,scdepth}. Recent works adapt predictors at test time using external optical flow~\citep{cvd,casualsam,gcvd} or experience replay~\citep{comoda}. For geometry foundation models, Free Geometry~\citep{freegeometry} optimizes multi-view attention with feature-level self-consistency, Self-Geometry~\citep{selfgeometry} uses 2D point correspondences, and VGGT-Align~\citep{vggtalign} adapts normalization layers. Unlike prior work, \papername\ adapts both depth and camera heads with low-rank corrections using calibrated photometric reprojection and internal depth consistency, carrying adapter weights and optimizer states across chunks.

See \suppl's~\cref{sec:app-related} for additional related work.
\section{Method}
\label{sec:method}

\subsection{Overview}
\label{sec:overview}
Given video frames $\{I_t\}_{t=1}^T$ and camera intrinsics $K \in \mathbb{R}^{3\times 3}$, \papername estimates per-frame depth map $D_t \in \mathbb{R}^{H \times W}$ and camera poses $E_t \in \mathrm{SE}(3)$ online. Built on VGGT~\citep{vggt,vggtlong}, we divide the sequence into overlapping temporal chunks $\{\mathcal{C}_j\}$ of size $w$ and stride $w-o$, sharing $o$ frames between adjacent chunks (\eg, $w=60, o=30$ yields frames $1\text{--}60$, $31\text{--}90$, and $61\text{--}120$).
For each chunk $\mathcal{C}_j$, the frozen backbone extracts visual features once. We then optimize low-rank (LoRA) corrections on the depth and camera heads for $N_j$ steps using multi-view photometric reprojection and cross-frame depth consistency (\cref{fig:pipeline}). The adapted chunk outputs final depth maps and local camera poses, while its learned adapter parameters and optimizer state propagate to chunk $\mathcal{C}_{j+1}$ as a warm start. \Cref{sec:problem,sec:objective,sec:stitch} detail head parameterization, self-supervised objectives, state propagation, and trajectory composition.

\subsection{Head Parameterization via LoRA}
\label{sec:problem}
We freeze all base weights of VGGT and inject low-rank (LoRA) adapter matrices~\citep{lora} exclusively into the prediction heads. For a weight matrix $W_\ell^0 \in \mathbb{R}^{m_\ell \times n_\ell}$ at layer $\ell$, the adapted weight is parameterized as:
\begin{equation}
\label{eq:lora}
  W_\ell = W_\ell^0 + B_\ell A_\ell,
\end{equation}
where $A_\ell \in \mathbb{R}^{r \times n_\ell}$ and $B_\ell \in \mathbb{R}^{m_\ell \times r}$ with low rank $r \ll \min(m_\ell, n_\ell)$. 

We denote the trainable adapter parameters in the depth and camera pose heads as $\Phi_d$ and $\Phi_p$, respectively, forming the full set of test-time parameters $\Phi = (\Phi_d, \Phi_p)$. Initializing all $B_\ell = 0$ guarantees that the network precisely reproduces its pretrained feed-forward predictions at the start of adaptation. Layer coverage, rank choices, and initialization details are provided in \suppl's~\cref{sec:app-impl}.
%
Because both depth and camera motion jointly govern the geometric warp between frames, we optimize $\Phi_d$ and $\Phi_p$ simultaneously. The backbone features are computed once and cached, so test-time updates evaluate only the lightweight heads.

\subsection{Self-Supervised Geometric Supervision}
\label{sec:objective}

\begin{figure*}[tbp]
  \centering
  \includegraphics[width=\linewidth]{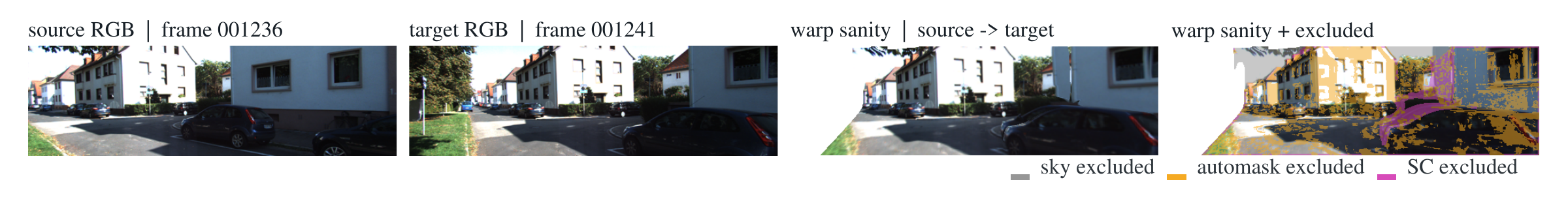}
  \caption{\textbf{Composite validity masking on a representative KITTI frame pair.} Target and source frames, warped source image, and filtered outlier regions: sky (\textcolor{skygray}{gray}), photometric auto-masking (\textcolor{automaskorange}{orange}), and scale-consistency outliers (\textcolor{scoutlierpink}{pink}).}
  \label{fig:masks}
\end{figure*}

Without ground truth, we adapt the network by enforcing cross-view consistency between adjacent frames within each chunk $\mathcal{C}_j$. We define a candidate set of directed frame pairs $\mathcal{P}_j = \{(t, s) \mid |t - s| \in \{1, 3, 5\}\}$, where $I_t$ and $I_s$ denote the target and source frames, respectively.

Let $T_{t\to s} = [R_{t\to s} \mid t_{t\to s}]$ with $R_{t\to s} \in \mathrm{SO}(3)$ and $t_{t\to s} \in \mathbb{R}^3$ be the relative pose from target frame $t$ to source frame $s$. For pixel $p \in I_t$ with homogeneous coordinates $\bar{p} = [u, v, 1]^\top$ and depth $D_t(p)$, the source-view warp is:
\begin{equation}
  p' = \pi\left( K \left( R_{t\to s}\, D_t(p)\, K^{-1} \bar{p} + t_{t\to s} \right) \right),
  \label{eq:warp}
\end{equation}
where $\pi(\cdot)$ is perspective division that maps homogeneous pixel coordinates to the image plane. Let $D^{\rm warp}_{t\to s}(p)$ denote the depth of the warped 3D point in the source camera frame, \ie, the third coordinate of $R_{t\to s} D_t(p) K^{-1} \bar{p} + t_{t\to s}$.
Based on this geometric warp, we use two complementary self-supervised residuals for each pixel $p$, where $\alpha \in [0,1]$ weights the SSIM term against the $\ell_1$ term and $\varepsilon$ is a small constant for numerical stability:
\begin{equation}
  \begin{aligned}
  \rho_{t,s}(p) &= \frac{\alpha}{2} \Bigl( 1 - \operatorname{SSIM}\bigl(I_t, I_{s\to t}\bigr)(p) \Bigr) \\
     &\quad + (1 - \alpha) \bigl\| I_t(p) - I_{s\to t}(p) \bigr\|_1,
  \end{aligned}
  \label{eq:photo}
\end{equation}
\begin{equation}
  e_{t,s}(p) = \frac{\bigl| D^{\rm warp}_{t\to s}(p) - D_s(p') \bigr|}
                    {D^{\rm warp}_{t\to s}(p) + D_s(p') + \varepsilon}.
  \label{eq:dc}
\end{equation}
Here, $I_{s\to t}$ denotes the source image warped into the target view via \cref{eq:warp}, with bilinear sampling throughout. $\operatorname{SSIM}(\cdot,\cdot)(p)$ evaluates the SSIM map over a local window centered at $p$, while the $\ell_1$ term compares pixel-wise RGB colors. The photometric residual $\rho_{t,s}(p)$ provides joint gradient signals to both depth and camera heads. The cross-frame depth consistency residual $e_{t,s}(p)$~\citep{scdepth} penalizes discrepancies between warped depth $D^{\rm warp}_{t\to s}(p)$ and predicted source depth $D_s(p')$ for cross-view scale coherence.

\paragraph{Robust Pixel Selection.}
A composite validity mask excludes occlusions, moving objects, and textureless skies:
\begin{equation}
\label{eq:mask_composite}
  M_{t,s}(p) = M^{\rm proj}_{t,s}(p) \cdot M^{\rm sky}_{t,s}(p) \cdot M^{\rm auto}_{t,s}(p) \cdot M^{\rm sc}_{t,s}(p),
\end{equation}
where $M^{\rm proj}_{t,s}(p)$ retains pixels that project within source image boundaries with $D^{\rm warp}_{t\to s}(p) > 0$. $M^{\rm sky}_{t,s}(p)$ excludes sky regions detected by SAM3~\citep{sam3} in outdoor scenes (set to $1$ indoors). The auto-masking $M^{\rm auto}_{t,s}(p)$ and scale-consistency mask $M^{\rm sc}_{t,s}(p)$ are defined as:
\begin{equation}
\label{eq:automask}
  \begin{aligned}
  M^{\rm auto}_{t,s}(p) &= \mathbf{1}\!\left[\rho_{t,s}(p) < \rho^{\rm id}_{t,s}(p)\right], \\
  M^{\rm sc}_{t,s}(p) &= \operatorname{erode}\!\left(\mathbf{1}\!\left[e_{t,s}(p) < \tau\right]\right),
  \end{aligned}
\end{equation}
where $\mathbf{1}[\cdot]$ is the indicator function, $\operatorname{erode}(\cdot)$ denotes morphological erosion, and $\tau$ is a depth-consistency threshold. Here $\rho^{\rm id}_{t,s}(p)$ is the unwarped photometric error between $I_t$ and $I_s$, filtering out static regions and occlusions~\citep{monodepth2}, while erosion in $M^{\rm sc}_{t,s}(p)$ removes uncertain object boundaries. \Cref{fig:masks} illustrates the composite masking effect.

\paragraph{Joint Objective.}
For each admitted pair $(t,s) \in \mathcal{P}_j^+$, define its masked loss:
\begin{equation*}
  \ell_{t,s}(\Phi) \triangleq
  \frac{\sum_{p} M_{t,s}(p) \left[\rho_{t,s}(p) + \lambda\,e_{t,s}(p)\right]}
       {\sum_{p} M_{t,s}(p) + \varepsilon}.
\end{equation*}
We weight pairs equally regardless of valid area:
\begin{equation}
\label{eq:objective}
  \mathcal{L}_j(\Phi) \triangleq \frac{1}{|\mathcal{P}_j^+|}
  \sum_{(t,s) \in \mathcal{P}_j^+} \ell_{t,s}(\Phi).
\end{equation}
The residuals depend on $\Phi$ through the adapted predictions $\{D_t, E_t\}$, $\lambda$ balances the two terms, and gradients are not backpropagated through mask computations.

\subsection{State Propagation and Trajectory Composition}
\label{sec:stitch}

\paragraph{Sequential State Propagation.}
To enable continuous online learning along a video stream, chunk $\mathcal{C}_j$ inherits an adaptation state tuple $S_{j-1} = (\Phi_{j-1}, m_{j-1}, v_{j-1}, k_{j-1})$ from chunk $\mathcal{C}_{j-1}$, where $\Phi$ represents the LoRA parameters, and $(m, v, k)$ denote the first moment, second moment, and step counter of the Adam optimizer~\citep{adam}.

Starting from $S_{j-1}$, we perform $N_j$ optimization steps on chunk $\mathcal{C}_j$ by minimizing $\mathcal{L}_j(\Phi)$. After updating, we run a single forward pass with the optimized parameters $\Phi_j$ to obtain the final depth maps and local camera poses for the chunk. The updated state $S_j = (\Phi_j, m_j, v_j, k_j)$ is then passed to chunk $\mathcal{C}_{j+1}$ 
Carrying adapter parameters and optimizer momentum provides a warm start that amortizes adaptation across the video (\cref{sec:exp-ablations}).

\paragraph{Global Trajectory Composition.}
Each chunk estimates depth and camera motion within its local coordinate system. For full video evaluation, we align adjacent chunks using the $o$ overlapping frames. Using the predicted 3D pointmaps of the shared frames, we compute a $\mathrm{Sim}(3)$ transformation $T_{j\to j-1} = (s_j, R_j, t_j)$ via robust registration~\citep{vggtalign}. The cumulative transformation $G_j = G_{j-1} \circ T_{j\to j-1}$ maps local chunk predictions into the global coordinate frame of the first chunk. On KITTI Odometry, standard pose graph optimization with loop closure is applied to refine the global trajectory. For indoor benchmarks, chunk predictions are evaluated directly following standard protocols. Complete stitching and evaluation settings are detailed in \suppl's~\cref{sec:app-impl}.

\section{Experiments}
\label{sec:exp}

\begin{table*}[tbp]
\renewcommand{\arraystretch}{1.05}
\centering
\scriptsize
\setlength{\tabcolsep}{2.2pt}
\caption{\textbf{Camera tracking on KITTI Odometry.} ATE RMSE [m] ($\downarrow$). \texttt{Req.} in Calib. denotes use of provided camera intrinsics. $^{\S}$ marks published baseline numbers. LC denotes loop closure; Avg$^*$ excludes Seq.~01. Raw and adapted models use identical RANSAC chunk stitching. Baselines retain native settings. OOM denotes out of memory. 
Some baseline results are taken from VGGT-Motion~\cite{vggtmotion2026}.}
\label{tab:kitti}

\resizebox{\linewidth}{!}{%
\begin{tabular}{llcc rr rrrrrrrrrrr}
\toprule
& Method & Calib. & LC & Avg. & Avg.$^{*}$ & 00 & 01 & 02 & 03 & 04 & 05 & 06 & 07 & 08 & 09 & 10 \\
\midrule
\multirow{5}{*}{\rotatebox{90}{\scriptsize{SLAM}}} & ORB-SLAM2 (w/ LC) & Req. & \checkmark & 54.82 & 9.46 & \underline{6.03} & 508.34 & \underline{14.76} & \underline{1.02} & 1.57 & \underline{4.04} & 11.16 & 2.19 & 38.85 & \underline{8.39} & 6.63 \\
& ORB-SLAM3 & Req. & \checkmark & {16.30} & \underline{7.55} & 8.94 & 103.76 & 24.90 & \textbf{0.76} & \underline{0.79} & 5.33 & 12.87 & 2.55 & \textbf{4.45} & \underline{8.39} & \underline{6.57} \\
& LDSO              & Req. & \checkmark & 22.43 & 23.50 & 9.32 & \textbf{11.68} & 31.98 & 2.85 & 1.22 & 5.10 & 13.55 & 2.96 & 129.02 & 21.64 & 17.36 \\
& DROID-SLAM        & Req. & --         & 100.28 & 75.85 & 92.10 & 344.60 & 107.61 & 2.38 & 1.00 & 118.50 & 62.47 & 21.78 & 161.60 & 72.32 & 118.70 \\
& DPV-SLAM++        & Req. & \checkmark & 25.75 & 27.14 & 8.30 & \underline{11.86} & 39.64 & 2.50 & \textbf{0.78} & 5.74 & 11.60 & \underline{1.52} & 110.90 & 76.70 & 13.70 \\
\midrule
\multirow{6}{*}{\rotatebox{90}{\scriptsize{Geometry}}} & CUT3R             & No & --         & -- & -- & \textsc{OOM} & \textsc{OOM} & \textsc{OOM} & 148.07 & 22.31 & \textsc{OOM} & \textsc{OOM} & \textsc{OOM} & \textsc{OOM} & \textsc{OOM} & \textsc{OOM} \\
& VGGT              & No & --         & -- & -- & \textsc{OOM} & \textsc{OOM} & \textsc{OOM} & \textsc{OOM} & \textsc{OOM} & \textsc{OOM} & \textsc{OOM} & \textsc{OOM} & \textsc{OOM} & \textsc{OOM} & \textsc{OOM} \\
& VGGT-Long (60)    & No & \checkmark & 26.36 & 19.30 & 8.06 & 96.96 & 34.16 & 6.83 & 4.16 & 9.15 & {4.68} & 2.68 & 63.15 & 32.24 & 27.87 \\
& VGGT-Long (90)    & No & \checkmark & 22.72 & 20.94 & 11.97 & 40.51 & 49.85 & 5.41 & 2.86 & 9.88 & 6.07 & 3.47 & 66.27 & 32.27 & 21.33 \\
& VGGT-Align$^{\S}$ & No & \checkmark & 19.99 & 15.49 & 7.74 & 65.11 & 47.04 & 5.12 & 2.55 & 4.97 & \underline{4.21} & 4.48 & 43.98 & 23.11 & 11.66 \\
& VGGT (raw, no TTA) & Req. & \checkmark & 18.09 & 12.99 & {7.55} & 69.09 & 41.72 & 5.83 & 1.08 & 4.68 & 5.49 & 2.22 & 32.86 & 17.92 & 10.61 \\
\midrule
\multirow{2}{*}{\rotatebox{90}{\tiny{Other}}} & Scal3R & No & \checkmark & \underline{14.55} & -- & -- & -- & -- & -- & -- & -- & -- & -- & -- & -- & -- \\
& GPA-VGGT            & Req. & -- & -- & -- & -- & -- & -- & -- & -- & -- & -- & 12.54 & -- & 21.43 & -- \\
\midrule
\multirow{4}{*}{\rotatebox{90}{\scriptsize{TTA}}} & TTT3R$^{\S}$          & No & -- & 177.73 & -- & -- & -- & -- & -- & -- & -- & -- & -- & -- & -- & -- \\
& TTT3R (our protocol)        & No & \checkmark & 184.18 & 151.10 & 173.51 & 514.96 & 253.11 & 135.26 & 13.22 & 152.45 & 133.79 & 64.57 & 254.26 & 193.85 & 137.01 \\
& VGG-T$^3$   & Req. & \checkmark & 47.95 & 46.59 & 52.29 & 61.57 & 179.71 & 5.08 & 3.12 & 46.83 & 30.29 & 12.58 & 52.78 & 55.49 & 27.77 \\
& \textbf{\papername\ (ours)}     & Req. & \checkmark & \textbf{6.15} & \textbf{3.22} & \textbf{2.71} & 35.49 & \textbf{6.32} & 1.80 & 0.92 & \textbf{1.89} & \textbf{1.57} & \textbf{1.35} & \underline{6.09} & \textbf{6.50} & \textbf{3.04} \\
\bottomrule
\end{tabular}}
\end{table*}
\begin{figure*}[tbp]
  \centering
  \includegraphics[width=0.9\linewidth]{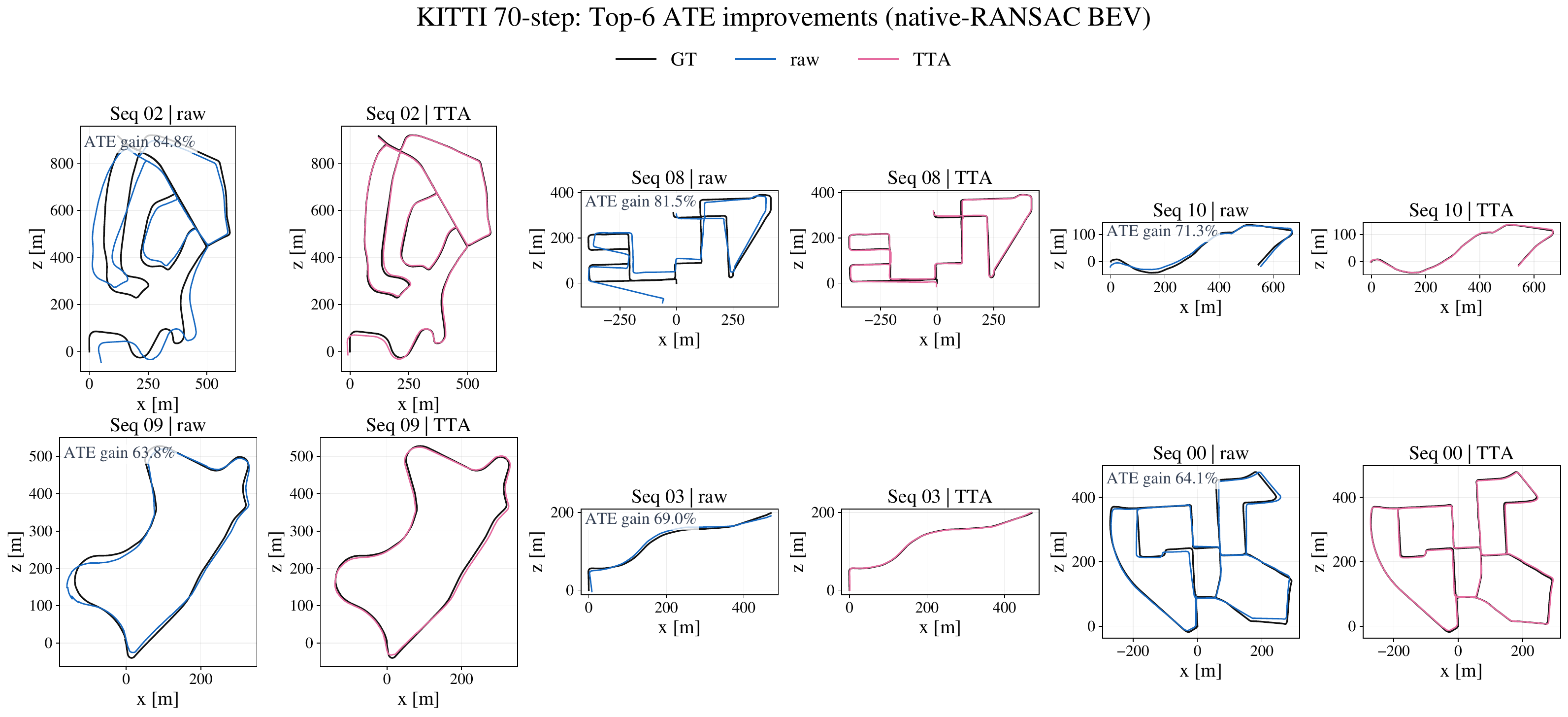}
  \caption{\textbf{Bird's-eye view trajectories on KITTI Odometry.} Reconstructed camera paths for sequences 02, 08, 10, 06, 03, and 00. Ground truth is shown in black, raw VGGT in \textcolor{vggtblue}{blue}, and \papername\ in \textcolor{oursdig}{pink}. Both use identical RANSAC chunk stitching.}
  \label{fig:kitti-trajectories}
\end{figure*}

\begin{figure*}[tbp]
  \centering
  \includegraphics[width=\textwidth,trim=1.5pt 1.5pt 1.5pt 1.5pt,clip]{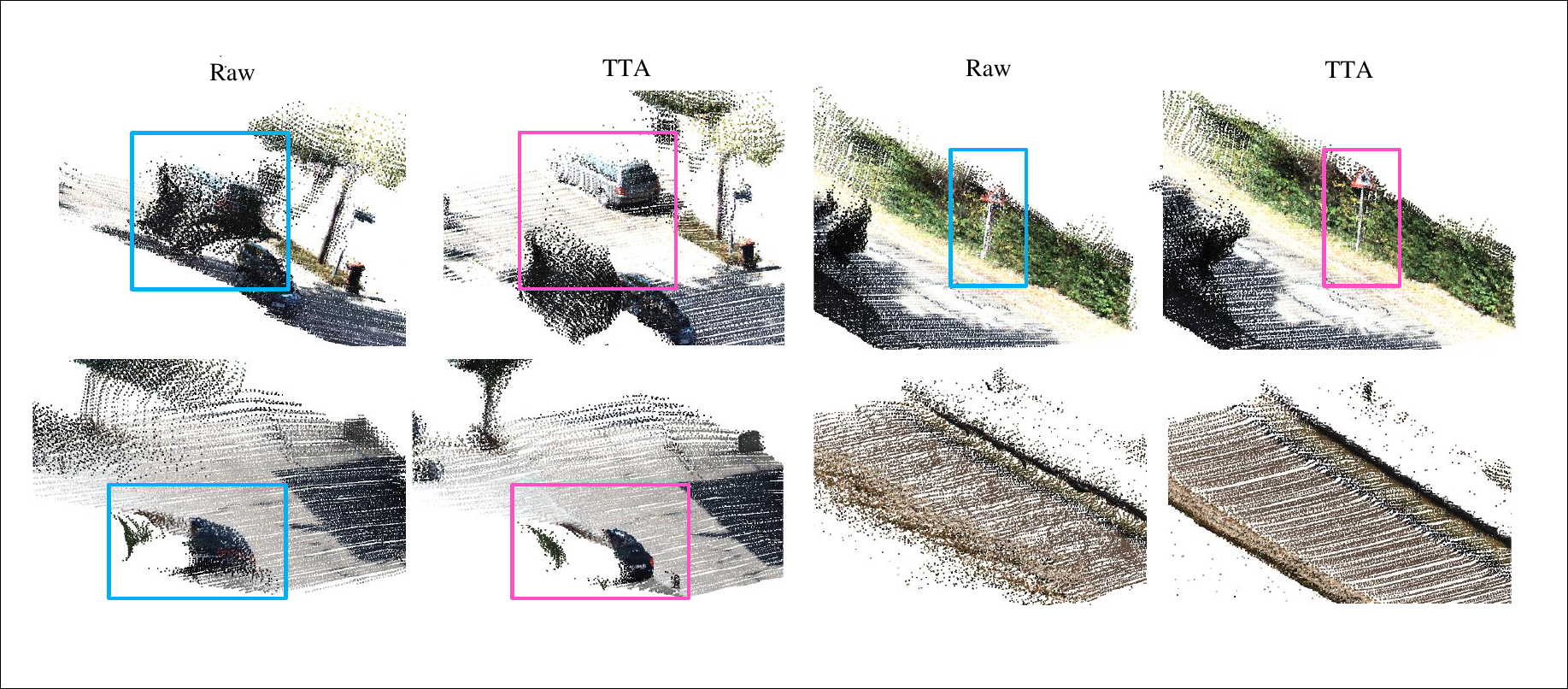}
  \caption{\textbf{Point-cloud reconstructions on KITTI Odometry.} 3D point clouds from raw VGGT (left) versus \papername (right) rendered under identical viewpoints and camera parameters.}
  \label{fig:pointcloud}
\end{figure*}

\begin{table*}[!t]
\centering

\begin{minipage}[t]{0.22\textwidth}
  \vspace{0pt}
  \centering
  \scriptsize
  \setlength{\tabcolsep}{3pt}
  \renewcommand{\arraystretch}{1.12}
  \caption{\textbf{KITTI Depth.} Median-scaled AbsRel.}
  \label{tab:kitti-depth}
  \begin{tabular*}{\linewidth}{@{\extracolsep{\fill}}lr@{}}
  \toprule
  Method & AbsRel $\downarrow$ \\
  \midrule
  VGGT (raw) & \underline{0.064} \\
  TTT3R & 0.087 \\
  VGG-T$^3$ & 0.067 \\
  \textbf{\papername} & \textbf{0.060} \\
  \bottomrule
  \end{tabular*}
\end{minipage}\hfill
%
\begin{minipage}[t]{0.38\textwidth}
  \vspace{0pt}
  \centering
  \scriptsize
  \setlength{\tabcolsep}{3pt}
  \renewcommand{\arraystretch}{1.12}
  \caption{\textbf{VKITTI2.} Mean ATE (m) and
  median-scaled AbsRel.}
  \label{tab:vkitti}
  \begin{tabular*}{\linewidth}{@{\extracolsep{\fill}}lccc@{}}
  \toprule
  Method & \shortstack{Global\\ATE $\downarrow$}
         & \shortstack{Local\\ATE $\downarrow$}
         & AbsRel $\downarrow$ \\
  \midrule
  VGGT (raw) & \underline{1.19} & \underline{0.12} & 0.065 \\
  TTT3R & 31.46 & 2.39 & 0.077 \\
  VGG-T$^3$ & 3.61 & 0.46 & \underline{0.061} \\
  \textbf{\papername}
    & \textbf{1.11} & \textbf{0.07} & \textbf{0.055} \\
  \bottomrule
  \end{tabular*}
\end{minipage}\hfill
%
\begin{minipage}[t]{0.36\textwidth}
  \vspace{0pt}
  \centering
  \scriptsize
  \setlength{\tabcolsep}{3pt}
  \renewcommand{\arraystretch}{1.12}
  \caption{\textbf{Efficiency on KITTI ($w60/o30$).}}
  \label{tab:efficiency}
  \begin{tabular*}{\linewidth}{@{\extracolsep{\fill}}lrr@{}}
  \toprule
  Metric & VGGT-Align & \papername \\
  \midrule
  Mean ATE (m) $\downarrow$ & 18.06 & \textbf{6.15} \\
  Measured time (s)         & 22,194.32 & 22,206.29 \\
  Mean updates/chunk       & 38.50 & 70.00 \\
  \midrule
  Peak allocated (GiB)     & 12.36 & 26.42 \\
  Peak reserved (GiB)      & 13.04 & 39.64 \\
  Max.\ device (GiB)       & 13.73 & 40.35 \\
  \bottomrule
  \end{tabular*}
\end{minipage}

\end{table*}
\begin{table*}[t]
\centering
\begin{minipage}[t]{0.49\textwidth}
  \centering
  \scriptsize
  \setlength{\tabcolsep}{2.4pt}
  \renewcommand{\arraystretch}{1.10}
  \caption{\textbf{ScanNet++ evaluation.} \textcolor{grey}{Grey text} indicates that offline training included the evaluation dataset.}
  \label{tab:scannet-results}
  \fittab{%
  \begin{tabular}{@{}lrrrrr@{}}
  \toprule
  Method & AUC@30 $\uparrow$ & AUC@15 $\uparrow$ & AUC@5 $\uparrow$ & AUC@3 $\uparrow$ & AbsRel $\downarrow$ \\
  \midrule
  VGGT (raw) & 0.820 & 0.702 & 0.443 & 0.314 & 0.043 \\
  TTT3R & 0.498 & 0.313 & 0.100 & 0.049 & 0.052 \\
  VGG-T$^3$ & \textcolor{grey}{0.639} & \textcolor{grey}{0.460} & \textcolor{grey}{0.193} & \textcolor{grey}{0.108} & \textcolor{grey}{0.040} \\
  Free Geometry & \textbf{0.861} & \textbf{0.764} & \textbf{0.546} & \textbf{0.433} & \textbf{0.039} \\
  \papername\ (ours) & \underline{0.843} & \underline{0.741} & \underline{0.520} & \underline{0.408} & \underline{0.041} \\
  \bottomrule
  \end{tabular}}
\end{minipage}\hfill
\begin{minipage}[t]{0.49\textwidth}
  \centering
  \scriptsize
  \setlength{\tabcolsep}{2.4pt}
  \renewcommand{\arraystretch}{1.10}
  \caption{\textbf{7Scenes evaluation.} Pose AUC and median-scaled depth AbsRel.}
  \label{tab:7scenes-results}
  \fittab{%
  \begin{tabular}{@{}lrrrrr@{}}
  \toprule
  Method & AUC@30 $\uparrow$ & AUC@15 $\uparrow$ & AUC@5 $\uparrow$ & AUC@3 $\uparrow$ & AbsRel $\downarrow$ \\
  \midrule
  VGGT (raw) & 0.772 & 0.618 & 0.295 & 0.178 & 0.073 \\
  TTT3R & 0.700 & 0.498 & 0.171 & 0.085 & 0.071 \\
  VGG-T$^3$ & 0.662 & 0.477 & 0.179 & 0.089 & \underline{0.071} \\
  Free Geometry & \underline{0.786} & \underline{0.638} & \textbf{0.331} & \textbf{0.208} & \underline{0.071} \\
  \papername\ (ours) & \textbf{0.796} & \textbf{0.656} & \underline{0.320} & \underline{0.188} & \textbf{0.067} \\
  \bottomrule
  \end{tabular}}
\end{minipage}

\par
\centering
\scriptsize
\setlength{\tabcolsep}{3.5pt}
\renewcommand{\arraystretch}{1.08}
\caption{\textbf{Orthogonality with feature-matching adaptation.} Starting from Free Geometry predictions on ScanNet++ and 7Scenes, respectively, \papername runs 10 adaptation steps per chunk.}
\label{tab:free-geometry-continuation}
\fittab{%
\begin{tabular}{@{}llrrrrr@{}}
\toprule
Dataset & Method & AUC@30 $\uparrow$ & AUC@15 $\uparrow$ & AUC@5 $\uparrow$ & AUC@3 $\uparrow$ & AbsRel $\downarrow$ \\
\midrule
ScanNet++ & Free Geometry & 0.861 & 0.764 & 0.546 & 0.433 & 0.039 \\
           & \papername\ + Free Geometry & \textbf{0.875} & \textbf{0.786} & \textbf{0.572} & \textbf{0.458} & \textbf{0.038} \\
7Scenes & Free Geometry & 0.786 & 0.638 & 0.331 & 0.208 & 0.071 \\
          & \papername\ + Free Geometry & \textbf{0.804} & \textbf{0.668} & \textbf{0.354} & \textbf{0.220} & \textbf{0.069} \\
\bottomrule
\end{tabular}}

\end{table*}

\begin{figure*}[t]
\input{figs/depth_qualitative}
\par
\input{figs/step_sweep}
\end{figure*}

\subsection{Experimental Setup}
\label{sec:exp-setup}

\paragraph{Datasets and Metrics.}
We evaluate \papername across five video reconstruction benchmarks covering diverse motion patterns and scene structures:
\begin{itemize}[leftmargin=*,nosep]
  \item \textbf{Outdoor Driving:} KITTI Odometry~\citep{kitti} (11 sequences) and KITTI Depth~\citep{kittidepth} (500 frames, 13 streams).
  \item \textbf{Synthetic Driving:} Virtual KITTI 2 (VKITTI2)~\citep{vkitti2} (100 multi-view driving streams comprising 1,340 chunks).
  \item \textbf{Indoor Capture:} ScanNet++~\citep{scannetpp} (20 dense scenes, 386 chunks) and 7Scenes~\citep{sevenScenes} (7 sequences, 39 chunks).
\end{itemize}
For outdoor sequences, we evaluate camera tracking via Absolute Trajectory Error (ATE RMSE [m]) before and after loop closure, and depth via median-scaled Absolute Relative error (AbsRel). For indoor sequences, we follow CommonBench~\citep{vggtalign} and evaluate pose accuracy using Area Under the Curve (AUC@$\tau$ for $\tau \in \{30^\circ, 15^\circ, 5^\circ, 3^\circ\}$) and median-scaled depth AbsRel. Complete metric definitions and aggregation protocols are described in \suppl's~\cref{sec:app-impl}.

\paragraph{Baselines.}
We compare against classical vSLAM methods (ORB-SLAM2/3~\citep{orbslam2,orbslam3}, LDSO~\citep{ldso}, DROID-SLAM~\citep{droidslam}, DPV-SLAM++~\citep{dpvslam}), feed-forward multi-view models (CUT3R~\citep{cut3r}, VGGT~\citep{vggt}, VGGT-Long~\citep{vggtlong}), and test-time learning/adaptation techniques (TTT3R~\citep{ttt3r}, VGG-T$^3$~\citep{vggt3}, Free Geometry~\citep{freegeometry}, VGGT-Align~\citep{vggtalign}, and Scal3R~\citep{scal3r}). The \emph{VGGT (raw)} baseline uses the same chunked pipeline and stitcher as \papername with zero adapter corrections ($B_\ell = 0$) and identical calibration, data splits, and metric code.

\subsection{Outdoor Driving Benchmarks}
\label{sec:exp-outdoor}

\paragraph{KITTI Odometry.}
\Cref{tab:kitti} presents tracking performance across all eleven KITTI sequences. With $N_j = 70$ adaptation updates per chunk, \papername cuts mean post-loop ATE from $18.09$\,m to $6.15$\,m, a $65.99\%$ error reduction over raw VGGT. Crucially, \papername improves tracking on all eleven individual sequences. Even before loop closure, adaptation lowers mean trajectory error from $31.78$\,m to $8.87$\,m, demonstrating that the primary gain stems from locally consistent geometry rather than subsequent pose-graph stitching. Furthermore, \papername outperforms all specialized vSLAM baselines (including ORB-SLAM3, $16.30$\,m) and feed-forward long-video approaches. \Cref{fig:kitti-trajectories} visualizes the bird's-eye-view trajectories of six representative sequences: the adapted prediction closely follows the ground-truth path where raw VGGT drifts substantially.

Beyond trajectories, \Cref{fig:pointcloud} compares point-cloud reconstructions of representative KITTI frames under identical viewpoints and rendering settings. After adaptation, many objects are visibly sharper and more consistent with their true structure, and the road surface is reconstructed more cleanly, showing that learned corrections improve both camera trajectories and scene geometry.

\paragraph{KITTI Depth.}
As shown in \cref{tab:kitti-depth}, \papername reduces median-scaled depth AbsRel from $0.064$ to $0.060$ across 13 camera streams. This confirms that jointly adapting depth and pose heads produces mutually beneficial geometric corrections rather than trading depth fidelity for camera accuracy. Representative RGB, ground-truth, raw, and adapted depth maps are shown in \cref{fig:depth-qualitative}.

\subsection{Synthetic Driving Video}
\label{sec:exp-vkitti}

On VKITTI2 (\cref{tab:vkitti}), \papername reduces global ATE from $1.19$\,m to $1.11$\,m and cuts local chunk ATE from $0.12$\,m to $0.07$\,m (a $40.2\%$ relative improvement), while decreasing depth AbsRel from $0.065$ to $0.055$. The substantial gain in local chunk ATE underscores that test-time adaptation directly resolves chunk-level metric drift.

\subsection{Indoor Handheld Capture}
\label{sec:exp-indoor}

\paragraph{ScanNet++ and 7Scenes.}
\Cref{tab:scannet-results,tab:7scenes-results} report pose AUC and depth accuracy on complex indoor handheld videos. On ScanNet++, \papername improves pose AUC over raw VGGT across all thresholds, while reducing depth AbsRel. On 7Scenes, \papername improves pose AUC at all thresholds and achieves the lowest depth AbsRel ($0.067$) among tested methods. \Cref{fig:depth-qualitative} compares depth maps.

\paragraph{Orthogonality to Feature-Matching Adaptation.}
To verify that our output-level geometric adaptation is orthogonal to feature-level adaptation, we initialize with Free Geometry's released aggregator LoRA weights and run 10 additional updates. \Cref{tab:free-geometry-continuation} shows that \papername + Free Geometry improves AUC and reduces depth AbsRel on both datasets, confirming complementarity.

\subsection{Ablation Studies and Analysis}
\label{sec:exp-ablations}

We analyze causal state propagation, optimization dynamics, sensitivity to camera intrinsics, and computational efficiency on KITTI Odometry. Detailed state-propagation results and additional ablations on LoRA rank and validity masks are provided in \suppl's~\cref{sec:app-ablations}.

\paragraph{Causal State Propagation.}
Across eleven sequences, direct geometry barely improves over raw (\(18.09 \to 17.24\,\)m). Resetting adapters and Adam per chunk yields \(8.25\,\)m; carrying \(\Phi\) reaches \(6.70\,\)m, while full carry including \((m,v,k)\) achieves \(6.15\,\)m (\cref{fig:step-sweep}(a)). Adapters preserve cross-chunk memory, while optimizer momentum smooths updates, supporting parameter-space adaptation.

\paragraph{Optimization Dynamics.}
Since adjacent chunks share overlapping frames, we evaluate the photometric residual strictly on the newly incoming frames within each chunk across Seq.~09, ensuring \textit{carry} and \textit{reset} update these frames for the exact same number of steps (\Cref{fig:step-sweep} (b)(c)). While \textit{carry} begins with a slightly higher initial residual on new frames, it converges substantially faster once optimization starts, attaining a lower 70-step residual across almost all chunks (\Cref{fig:step-sweep} (b)) and matching \textit{reset}'s 70-step target in a median of 50 updates (\Cref{fig:step-sweep} (c)). This confirms that carrying historical states improves initialization and accelerates test-time adaptation on new observations.

\paragraph{Camera Intrinsics.}
On KITTI, VGGT's predicted focal lengths have appreciable calibration errors
and vary with window context. Using these predictions sharply reduces
adaptation gains; keeping them frozen even increases mean trajectory error
over raw VGGT. Whether frozen or jointly optimized, predicted intrinsics
often yield lower adaptation loss but higher ATE than calibrated intrinsics,
underscoring our reliance on calibration as a strong geometric prior.
See \suppl's \Cref{sec:app-intrinsics} for prediction-error analysis,
full-sequence results, and optimization diagnostics.

\paragraph{Runtime and Efficiency Analysis.}

On KITTI, we cache frozen aggregator outputs and adapt only
LoRA parameters in the depth and camera heads.
The amortized measured cost is $0.41$\,s per update,
with peak allocated GPU memory of $26.42$\,GiB
(\cref{tab:efficiency}).
VGGT-Align TTA uses a loss similar to ours but a substantially different parameterization. Under approximately matched measured time budgets and with calibrated intrinsics, it achieves a mean ATE of \(18.06\,\)m, essentially unchanged from unadapted VGGT (\(18.09\,\)m). \papername
reduces mean ATE by $65.95\%$ relative to
it. 
See \suppl's \cref{sec:app-impl} for the evaluation protocol.
\section{Discussion and Conclusion}
\label{sec:limits}
This paper presented \papername, a self-supervised online test-time adaptation method for video 3D reconstruction. Keeping the VGGT backbone frozen, \papername\ jointly adapts the depth and camera heads with lightweight low-rank corrections, supervised only by multi-view photometric reprojection and cross-frame depth consistency computed on the video itself. Adaptation proceeds causally over overlapping chunks, carrying both adapter parameters and optimizer momentum forward, so corrections learned on earlier frames benefit later predictions. Across five benchmarks, \papername\ consistently improves camera tracking and depth over raw VGGT---most notably reducing the mean post-loop ATE on KITTI Odometry by $66\%$. 
Our sliding-window approach remains computationally expensive for long videos. It also requires calibrated camera intrinsics. We will explore efficient inference and methods for jointly optimizing intrinsics from video in the future.

\section{LLM Usage Statement}
\label{sec:app-llm}
In this work, we used generative AI tools (GPT-5.6 Sol, Claude Opus 5.5, and Gemini 3.8 Flash) for three tasks with required disclosure: implementing parts of the method and evaluation code, supporting the qualitative analysis of reconstructions and trajectories, and helping interpret experimental results. Additionally, we used these tools to draft parts of the paper, edit software code, and improve the readability of the manuscript.

We reviewed all AI-assisted work. All AI-assisted code was reviewed by the authors before use in the reported experiments. All reported numbers were taken directly from the outputs of our evaluation scripts. AI-suggested interpretations of results and qualitative observations were retained only after the authors checked them against the corresponding tables, figures, and ablations. The authors take full responsibility for the final content of this work, including text, claims, and artifacts produced with the aid of generative AI.

\FloatBarrier

\clearpage
{
  \small
  \bibliographystyle{ieeenat_fullname}
  \bibliography{iclr2027_conference}
}
\clearpage
\appendix

\addcontentsline{toc}{section}{Appendix}
\renewcommand{\thepart}{}      
\renewcommand{\partname}{}     
\part{\Large\centerline{Appendix}}
\parttoc

\section{Implementation and Training Details}
\label{sec:app-impl}

\paragraph{Evaluation Subsets and Data Preparation.}
\begin{itemize}[leftmargin=*,nosep]
  \item \textbf{KITTI Odometry:} Sequences 00--10 are evaluated with ground-truth poses from GPS/INS.
  \item \textbf{VKITTI2:} 100 photorealistic video streams under diverse weather and lighting, totaling 1,340 chunks.
  \item \textbf{KITTI Depth:} 500 owned test frames from 13 camera streams evaluated against LiDAR ground truth.
  \item \textbf{ScanNet++:} 20 handheld sequences (386 chunks).
  \item \textbf{7Scenes:} 7 indoor handheld sequences (39 chunks).
\end{itemize}

\paragraph{Pose Metrics and Aggregation Protocols.}
For indoor datasets (ScanNet++ and 7Scenes), CommonBench~\citep{vggtalign} aligns each chunk to its first camera frame and evaluates all unordered frame pairs. Pairwise error is computed as the maximum of rotation error and translation angular error. AUC@$\tau$ measures the mean cumulative recall over one-degree histogram bins from $0^\circ$ to $\tau^\circ$ for $\tau \in \{30^\circ, 15^\circ, 5^\circ, 3^\circ\}$. Under indoor $w30/o15$, each non-final chunk contributes its first 15 frames and the final chunk remaining all frames, so every frame is evaluated once. We compute CommonBench AUC from all unordered pairs in each owner chunk, pool pair errors within each scene, excluding cross-chunk pairs because their local gauges differ, and average scene AUCs equally across frames.

For outdoor sequences (KITTI and VKITTI2), ATE RMSE measures the root mean square error of camera positions after $\mathrm{Sim}(3)$ trajectory alignment. Global ATE uses the full composed trajectory, while local chunk ATE averages errors before composition.

\paragraph{Window Tails and Frame Ownership.}
A $w/o$ video stream initiates chunks at indices $0, w-o, 2(w-o), \dots$ until reaching the video end. The final chunk ingests all remaining frames without zero-padding. For indoor evaluation with \(w=30\) and \(o=15\), each non-final chunk contributes only its first 15 frames, while the final chunk contributes all remaining frames, ensuring that each frame is evaluated exactly once. KITTI Depth assigns each frame strictly to its first-owner chunk.

\paragraph{Shared Adaptation Hyperparameters.}
Across all settings, low-rank adapters of rank $r=8$ are inserted into all Linear, Conv2d, and ConvTranspose2d layers of the depth and pose prediction heads. Depth and camera heads are jointly updated using functional Adam with learning rate $\eta$ and momentum parameters $(\beta_1, \beta_2) = (0.9, 0.999)$. Adaptation losses are computed over directed frame pairs with temporal offsets $\Delta = \{1, 3, 5\}$ ($\Delta = \{1\}$ for KITTI Depth). All $A_\ell$ matrices are initialized from a fixed random normal distribution, while $B_\ell$ is initialized to zero so the unadapted state exactly matches the pretrained model.

\paragraph{Camera Head Gradient Routing.}
Because VGGT's camera head refines poses iteratively over four steps, its default implementation detaches intermediate poses prior to both the head feedback and the residual addition, which blocks gradients from earlier refinement steps when supervising only the final prediction. We detach only the feedback input and preserve the additive residual path, allowing the final-pose test-time loss to backpropagate through all four refinement updates to the shared LoRA parameters without changing forward predictions.

\paragraph{Detailed Objective Formulations.}
Predicted depth maps are clamped to $[0.05\,\bar{D}_t, \min(10\,\bar{D}_t, 200\,\text{m})]$, where $\bar{D}_t = \operatorname{median}(D_t)$. SSIM employs a $3\times 3$ window, and $L_1$ is averaged across RGB channels with weighting $\alpha = 0.85$. We use $\lambda =0.5$. The projection validity mask $M^{\rm proj}$ requires all pixels in a $3\times 3$ neighborhood to project within the image boundaries with positive depth. The depth consistency threshold is set to $\tau = 0.1$ with a morphological erosion radius of $3$. Denominators use $\varepsilon = 10^{-7}$ for stability.

\paragraph{Per-Dataset Configurations.}
\Cref{tab:app-settings} summarizes the per-dataset hyperparameter configurations. 
Fixing the overlap ratio at $50\%$, we adapt the window length to the target task: $60/30$ on KITTI Odometry and VKITTI2 provides ample shared 3D pointmaps for robust cross-window $\text{Sim}(3)$ alignment, $30/15$ on ScanNet++ and 7Scenes balances local multi-view context and efficiency for chunk-level evaluation under CommonBench, and $10/5$ on the pre-subsampled KITTI Depth avoids excessive spatial spans that would degrade VGGT reconstruction. 
At the frame level, the sampling stride is tuned to native camera motion to secure sufficient parallax while maintaining cross-view overlap for photometric supervision. 
Meanwhile, the learning rate reflects the pretrained VGGT's initial quality, ranging from $3\times 10^{-4}$ on real-world KITTI for active geometric correction and $10^{-4}$ on indoor scenes for balanced adaptation, down to $3\times 10^{-5}$ on synthetic VKITTI2 for conservative refinement upon a strong pretrained initialization.

\paragraph{Efficiency Evaluation Protocol.}
We use the setting of $w60 o30$ on KITTI. For the efficiency comparison, both methods share calibrated intrinsics and the output pipeline. ATE averages sequences 00--10 after $\mathrm{Sim}(3)$ alignment; time totals 769 chunks. Timing includes loading, warmup, transfer, geometric preparation, adaptation, and final inference. Memory reports monitored chunk-stage maxima; device usage is sampled every 5\,s.

\begin{table*}[tbp]
\centering
\scriptsize
\setlength{\tabcolsep}{4pt}
\renewcommand{\arraystretch}{1.12}
\caption{\textbf{Adaptation hyperparameters across benchmarks.} $N_j$ denotes test-time update steps per chunk; LR is the learning rate shared by depth and pose heads.}
\label{tab:app-settings}
\begin{tabular}{@{}lccccccc@{}}
\toprule
Dataset & Window/overlap & $N_j$ & LR & Frame stride & $\Delta$ & $M^{\rm auto}$ & Sky \\
\midrule
KITTI Odometry & $w60/o30$ & 70 & $3\times10^{-4}$ & 1  & $1,3,5$ & per chunk  & SAM3 \\
VKITTI2        & $w60/o30$ & 50 & $3\times10^{-5}$ & 1  & $1,3,5$ & per chunk  & SAM3 \\
KITTI Depth    & $w10/o5$  & 50 & $3\times10^{-4}$ & 1  & $1$     & per chunk  & SAM3 \\
ScanNet++      & $w30/o15$ & 50 & $10^{-4}$        & 1  & $1,3,5$ & per update & --   \\
7Scenes        & $w30/o15$ & 50 & $10^{-4}$        & 11 & $1,3,5$ & per update & --   \\
\bottomrule
\end{tabular}
\end{table*}

\section{Discussion on Camera Intrinsics}
\label{sec:app-intrinsics}

\begin{figure*}[t]
  \centering
  \includegraphics[width=\textwidth]{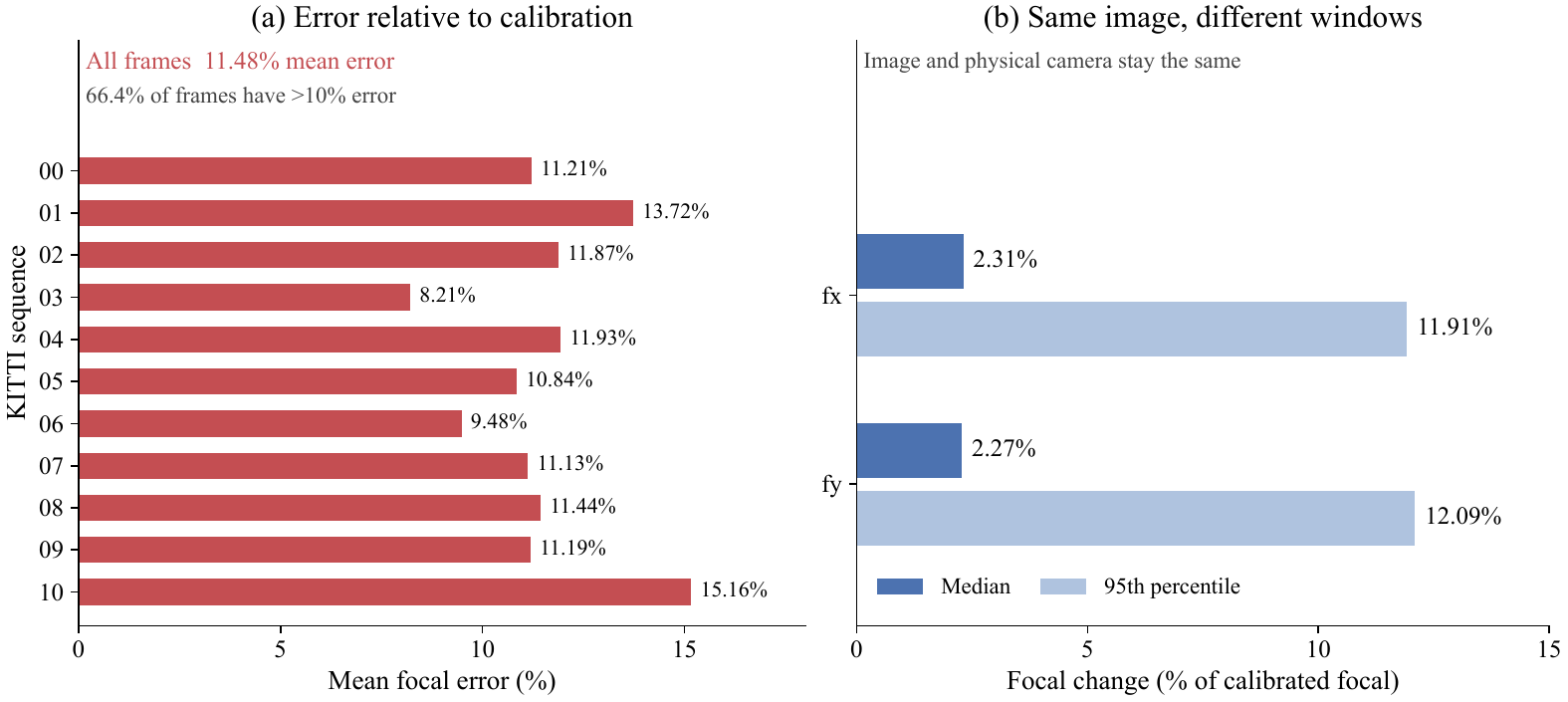}
  \caption{\textbf{Accuracy and stability of VGGT-predicted intrinsics
  on KITTI.}
  Left: mean absolute relative focal error by sequence.
  Across all 23,201 frames, the mean error is 11.48\%, and 66.4\% of
  frames exceed 10\% error.
  Right: focal changes for the same image across overlapping windows,
  normalized by the calibrated focal length.
  Median changes are 2.31\% for $f_x$ and 2.27\% for $f_y$;
  the corresponding 95th percentiles are 11.91\% and 12.09\%.}
  \label{fig:intrinsics-accuracy}
\end{figure*}

\begin{figure*}[t]
  \centering
  \includegraphics[width=\textwidth]{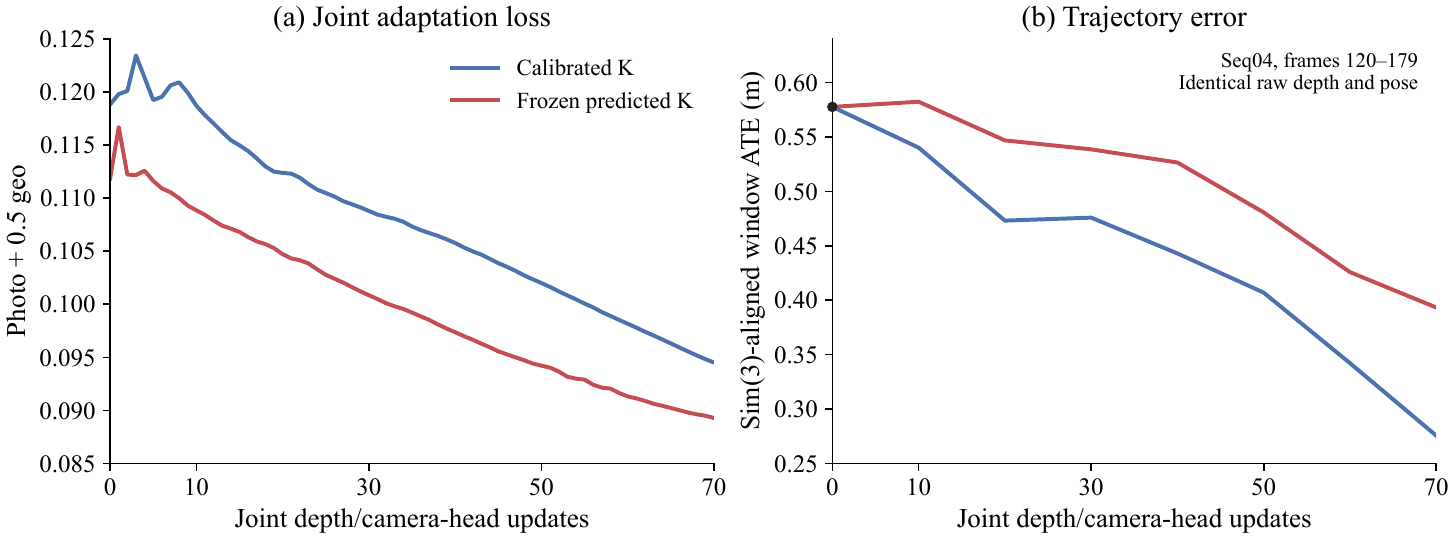}
  \caption{\textbf{Frozen predicted intrinsics: lower loss, higher ATE
  than the calibrated control.}
  On KITTI Seq.~04, frames 120--179, both runs start from identical raw
  depth and pose and jointly adapt the depth and camera heads for
  70 updates, with $K$ fixed.
  Left: the training objective in \cref{eq:objective}, with $\lambda=0.5$.
  Right: window ATE after $\mathrm{Sim}(3)$ alignment.
  Both runs start at 0.578\,m ATE.
  At step 70, predicted $K$ yields loss 0.08928 and ATE 0.393\,m,
  versus 0.09451 and 0.276\,m with calibrated $K$.}
  \label{fig:intrinsics-frozen}
\end{figure*}

\begin{figure*}[t]
  \centering
  \includegraphics[width=\textwidth]{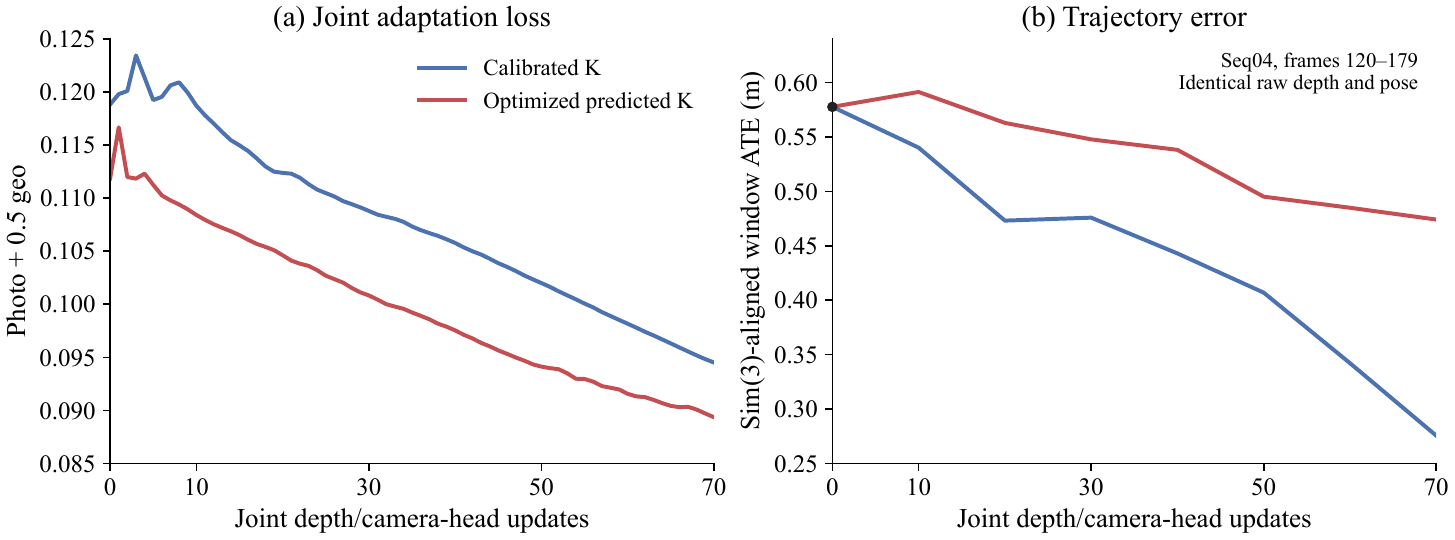}
  \caption{\textbf{Joint focal optimization retains the loss--ATE
  mismatch.}
  The window, initialization, and optimization settings match
  \cref{fig:intrinsics-frozen}, with predicted focal lengths now updated
  through the camera head.
  At step 70, the predicted-intrinsics variant reaches loss 0.08935
  and ATE 0.474\,m, versus 0.09451 and 0.276\,m with calibrated $K$.
  Its mean absolute relative focal error increases from 11.20\%
  to 15.68\%.}
  \label{fig:intrinsics-free}
\end{figure*}
\begin{table*}[t]
  \centering
  \small
  \setlength{\tabcolsep}{10pt}
  \caption{\textbf{Effect of intrinsics on full-sequence KITTI odometry.}
  Entries are trajectory ATE RMSE in meters after $\mathrm{Sim}(3)$
  alignment; Mean weights all 11 sequences equally. The raw baselines differ because trajectory stitching uses point clouds
reconstructed from predicted depth and poses, and changing $K$ alters
the depth back-projection used to construct these point clouds.
  All adaptation variants use 60-frame windows with 30-frame overlap
  and 70 updates per window.}
  \label{tab:intrinsics-sequences}
\begin{tabular}{crrrrr}
  \toprule
  & \multicolumn{2}{c}{Calibrated $K$}
  & \multicolumn{3}{c}{Predicted $K$} \\
  \cmidrule(lr){2-3}
  \cmidrule(lr){4-6}
  Sequence & Raw & Adapted & Raw & Frozen $K$ & Optimized $K$ \\
  \midrule
  00 & 7.55  & 2.71  & 8.47  & 9.59  & 7.77  \\
  01 & 69.09 & 35.49 & 35.21 & 40.03 & 51.31 \\
  02 & 41.72 & 6.32  & 40.94 & 42.43 & 27.85 \\
  03 & 5.83  & 1.80  & 5.43  & 6.10  & 7.60  \\
  04 & 1.08  & 0.92  & 1.00  & 0.99  & 3.48  \\
  05 & 4.68  & 1.89  & 6.09  & 8.95  & 4.65  \\
  06 & 5.49  & 1.57  & 4.86  & 6.76  & 5.21  \\
  07 & 2.22  & 1.35  & 4.03  & 2.73  & 5.73  \\
  08 & 32.86 & 6.09  & 34.22 & 44.37 & 17.82 \\
  09 & 17.92 & 6.50  & 21.59 & 21.07 & 13.59 \\
  10 & 10.61 & 3.04  & 10.73 & 13.40 & 15.78 \\
  \midrule
  Mean & 18.09 & \textbf{6.15}
       & 15.69 & 17.86 & 14.62 \\
  \bottomrule
\end{tabular}
\end{table*}

\paragraph{Prediction accuracy and stability.}
\Cref{fig:intrinsics-accuracy} shows discrepancies between
VGGT's predicted focal lengths and KITTI calibration.
Predictions for the same image vary across overlapping windows despite
unchanged image content and physical camera intrinsics.

\paragraph{Impact on full-sequence adaptation.}
We compare fixed calibrated intrinsics, frozen VGGT predictions, and
VGGT predictions whose focal lengths are jointly updated through the
camera head. The predicted principal point remains at the image center.
All variants adapt both depth and camera heads, carrying adapter weights
and Adam state across windows.
\Cref{tab:intrinsics-sequences} shows that predicted intrinsics largely
erase the gains obtained with calibration; freezing them reverses the
average benefit of adaptation.

\paragraph{Lower loss with worse geometry.}
We uniformly sample five complete 60-frame windows from each KITTI
sequence, yielding 55 windows across sequences 00--10.
Each variant starts from identical raw depth and pose, zero adapter
corrections, and a fresh optimizer, retaining its own validity masks.
We compare the training objective ($\lambda=0.5$) and
$\mathrm{Sim}(3)$-aligned window ATE after 70 updates.
Ground-truth poses are used only for evaluation.

Relative to calibrated intrinsics, frozen and optimized predicted
intrinsics each produce higher ATE in 50/55 windows.
Lower loss coincides with higher ATE in 28/55 (50.9\%) and
40/55 (72.7\%) windows, respectively, spanning 10/11 and 11/11 sequences.
Among windows with lower loss, these proportions rise to
28/31 (90.3\%) and 40/44 (90.9\%).
The 95\% confidence intervals for the joint-event rates are
[36.4\%, 65.5\%] and [61.8\%, 83.6\%], obtained from
20,000 sequence-level bootstrap resamples.
\Cref{fig:intrinsics-frozen,fig:intrinsics-free} illustrate this mismatch
from a shared initialization; the optimized-intrinsics example also
exhibits increasing focal error as the objective decreases.

\paragraph{Geometric coupling.}
The reprojection in \cref{eq:warp} jointly depends on intrinsics, depth,
and pose. With erroneous fixed intrinsics, depth and pose updates can
partially compensate for calibration errors; allowing focal updates
introduces further coupled changes.
The observed mismatch is consistent with such compensation:
a lower self-supervised objective can accompany less accurate geometry.

\paragraph{Limitation and future work.}
Calibrated intrinsics provide a strong geometric prior, limiting the
current method's applicability to videos with unknown calibration.
Future work should integrate reliable self-calibration using temporal
consistency and geometric constraints to distinguish intrinsic errors
from depth and motion errors.

\section{Additional Ablation Studies}
\label{sec:app-ablations}

We study adapter and optimizer-state propagation on KITTI Odometry sequences 00--10, and evaluate adapter rank, support-mask policies, and intrinsics on Seq.~09. The Seq.~09 ablations use the standard configuration ($w60/o30$, 53 chunks and 1{,}591 frames, 70 updates per chunk, bidirectional frame pairs with $\Delta = \{1,3,5\}$, $\lambda = 0.5$, learning rate $3\times10^{-4}$, minimum pair support $\gamma = 0.15$, and RANSAC stitching with 500 iterations at seed 0). All 11 Seq.~09 runs completed all chunks with one loop constraint per chunk. In the following tables, \emph{raw} denotes the zero-adapter output and \emph{TTA} the adapted output; \emph{pre}/\emph{post} denote ATE before and after loop closure, both measured after chunk stitching. The raw output is regenerated per configuration, so small differences across raw rows are retained.

\paragraph{Adapter and Optimizer-State Propagation.}
\Cref{tab:app-state-ablation} separates the contributions of carried adapters and optimizer history. Carrying $\Phi$ lowers post-loop ATE from $8.25$ to $6.70$\,m; additionally retaining $(m,v,k)$ reduces it to $6.15$\,m, a further $8.1\%$ improvement. Adam's state preserves smoothed gradients ($m$), squared-gradient statistics ($v$), and the bias-correction step count ($k$)~\citep{adam}. The gain is consistent with reusing update directions and adaptive step scales across overlapping chunks.

\begin{table}[tbp]
\renewcommand{\arraystretch}{1.2}
\centering
\scriptsize
\setlength{\tabcolsep}{3pt}
\caption{\textbf{Causal state propagation on KITTI Odometry sequences 00--10.} Mean ATE RMSE (m) $\downarrow$. Pre/post: before/after loop closure. $\Phi$: adapter parameters; $(m,v,k)$: Adam state.}
\label{tab:app-state-ablation}
\resizebox{\linewidth}{!}{%
\begin{tabular}{lrrrr}
\toprule
Variant & Raw pre & Adapted pre & Raw post & Adapted post \\
\midrule
Carry $\Phi+(m,v,k)$ & 31.7768 & \textbf{8.8685} & 18.0937 & \textbf{6.1540} \\
Carry $\Phi$ only & 31.7768 & 9.1009 & 18.0937 & 6.6968 \\
Reset & 31.7768 & 13.0344 & 18.0937 & 8.2515 \\
Direct geometry & 31.7768 & 30.8327 & 18.0937 & 17.2370 \\
\bottomrule
\end{tabular}}
\end{table}

\paragraph{LoRA Rank Ablation.}
\Cref{tab:app-rank-ablation} reports camera tracking error across adapter ranks from $r=1$ to $r=64$. Every tested rank improves the raw trajectory after loop closure: TTA ATE ranges from $6.43$ to $6.92$\,m versus raw $17.92$\,m. The dependence on rank is non-monotonic—rank 2 performs best on this sequence ($6.43$\,m) while the main-text setting $r=8$ is only $0.01$\,m higher ($6.44$\,m). Increasing rank therefore does not consistently improve accuracy.

\begin{table}[tbp]
\renewcommand{\arraystretch}{1.2}
\centering
\scriptsize
\caption{\textbf{LoRA rank ablation on KITTI Odometry Seq.~09.} ATE RMSE in meters. All variants use composite validity masks and calibrated camera intrinsics.}
\label{tab:app-rank-ablation}
\resizebox{\linewidth}{!}{%
\begin{tabular}{lrrrr}
\toprule
Rank & Raw pre & TTA pre & Raw post & TTA post\\
\midrule
$r=1$  & 29.19 & 6.77 & 17.92 & 6.85 \\
$r=2$  & 29.19 & 8.67 & 17.92 & \textbf{6.43} \\
$r=4$  & 29.19 & 9.84 & 17.92 & 6.55 \\
$r=8$ (main) & 29.19 & 7.48 & 17.92 & 6.44 \\
$r=16$ & 29.19 & 6.92 & 17.92 & 6.92 \\
$r=32$ & 29.19 & 9.44 & 17.92 & 6.83 \\
$r=64$ & 29.19 & 6.84 & 17.92 & 6.72 \\
\bottomrule
\end{tabular}}
\end{table}

\paragraph{Mask Ablations.}
\Cref{tab:app-mask-intrinsics-ablation} compares individual masks with the full composite validity mask. Each \emph{only} policy retains projection validity and the named optional mask, disabling the other two. The combined mask achieves the lowest post-loop ATE ($6.44$\,m) versus automask-only ($6.69$\,m), sky-only ($6.93$\,m), and dynamic-SC-only ($7.19$\,m).

\begin{table}[tbp]
\renewcommand{\arraystretch}{1.2}
\centering
\scriptsize
\caption{\textbf{Validity mask ablation on KITTI Seq.~09.} Evaluated with rank $r=8$. The \emph{only} variants disable all optional masks except the specified one.}
\label{tab:app-mask-intrinsics-ablation}
\resizebox{\linewidth}{!}{%
\begin{tabular}{lrrrr}
\toprule
Variant & Raw pre & TTA pre & Raw post & TTA post\\
\midrule
All masks, calibrated $K$ & 29.19 & 7.48 & 17.92 & \textbf{6.44} \\
Sky only & 29.19 & 6.95 & 17.92 & 6.93  \\
Dynamic SC only & 29.19 & 10.88 & 17.92 & 7.19 \\
Automask only & 29.19 & 5.22 & 17.92 & 6.69 \\
\bottomrule
\end{tabular}}
\end{table}

\begin{table*}[!t]
\centering
\small
\caption{\textbf{Summary of mathematical notations.} Primary symbols and definitions used throughout the paper.}
\label{tab:notation}
\fittab{\begin{tabular}{@{}ll@{}}
\toprule
Symbol & Meaning \\
\midrule
$W_\ell^0, W_\ell$ & Base frozen weight and adapted weight at layer $\ell$ \\
$A_\ell, B_\ell, r$ & LoRA adapter decomposition matrices and adapter rank ($r \ll \min(m_\ell, n_\ell)$) \\
$\Phi_d, \Phi_p, \Phi$ & Trainable adapter parameters for depth head, pose head, and full model ($\Phi = (\Phi_d, \Phi_p)$) \\
$\mathcal C_j, w, o$ & $j$-th temporal video chunk; chunk window size; inter-chunk overlap frames \\
$N_j, \eta$ & Number of test-time optimization updates per chunk; adaptation learning rate \\
$I_t, D_t, E_t, K$ & RGB frame; predicted metric depth; world-to-camera pose $\in \mathrm{SE}(3)$; calibrated intrinsics \\
$\mathcal P_j, \mathcal P_j^+$ & Candidate frame pairs and admitted frame pairs within chunk $\mathcal C_j$ \\
$\rho_{t,s}, e_{t,s}$ & Multi-view photometric residual and cross-frame depth consistency residual \\
$\ell_{t,s}, \mathcal{L}_j$ & Masked frame-pair loss and chunk loss averaged over admitted pairs \\
$M_{t,s}$ & Composite validity mask ($M^{\rm proj} \cdot M^{\rm sky} \cdot M^{\rm auto} \cdot M^{\rm sc}$) \\
$m, v, k$ & Adam first-moment, second-moment buffers, and update step counter \\
$S_j$ & Causal adaptation state tuple $(\Phi_j, m_j, v_j, k_j)$ propagated from chunk $j$ to $j+1$ \\
$T_{j\to j-1}, G_j$ & Inter-chunk $\mathrm{Sim}(3)$ transformation and cumulative global trajectory alignment map \\
\bottomrule
\end{tabular}}
\end{table*}

\section{Detailed Related Work}
\label{sec:app-related}

\paragraph{Photometric Consistency and Scene-Level Geometric Optimization.}
Image consistency has long supported joint reasoning about scene structure and camera motion. Direct methods such as DTAM, LSD-SLAM, and DSO estimate geometry through photometric alignment, with different tracking, mapping, and optimization schemes~\citep{dtam,lsdslam,dso}. Feature-based systems such as ORB-SLAM and COLMAP instead establish image correspondences and refine camera poses and scene points through geometric reprojection constraints~\citep{orbslam,colmap}. In both cases, the variables adapted to a sequence describe its geometry.

Learned representations and optimizers build on this connection. CodeSLAM and DeepFactors optimize compact depth codes together with camera poses~\citep{codeslam,deepfactors}, while BA-Net performs feature-metric bundle adjustment over poses and depth-basis coefficients~\citep{banet}. DROID-SLAM uses learned correspondence updates within dense bundle adjustment, and MegaSaM extends joint camera and disparity estimation to challenging casual videos~\citep{droidslam,megasam}. These methods use learned components to guide geometric inference; their inference-time optimization updates codes or explicit geometry variables rather than fine-tuning the pretrained predictor on the target video.

\paragraph{Feed-Forward Geometry Models and Memory Architectures.}
DUSt3R~\citep{dust3r} predicts dense pointmaps from image pairs and combines them through global alignment, while MASt3R~\citep{mast3r} augments this representation with dense local features for image matching. Fast3R~\citep{fast3r} jointly reconstructs multiple views in a shared coordinate system in one forward pass. VGGT~\citep{vggt} predicts camera parameters, depth, pointmaps, and tracks using alternating frame-wise and global attention. Complementary designs address reference-frame symmetry in \(\pi^3\)~\citep{pi3} and optional geometric inputs in MapAnything~\citep{mapanything}. These models provide strong geometric predictions from visual context. Building on VGGT, we use self-supervision from the observed video to jointly adjust its depth and pose predictors.

Long-video reconstruction models incorporate history into the predictor: Spann3R~\citep{spann3r} reads from spatial memory, Point3R~\citep{point3r} maintains explicit spatial pointers, and LONG3R~\citep{long3r} combines gated memory retrieval with coarse-to-fine decoding. CUT3R~\citep{cut3r} updates a persistent latent state as observations arrive. StreamVGGT~\citep{streamvggt} and STream3R~\citep{stream3r} use causal attention with cached historical features, while WinT3R~\citep{wint3r} combines sliding-window reconstruction with a historical camera-token pool. LingBot-Map~\citep{lingbotmap} separates anchor context, recent dense features, and compressed trajectory history. R\(^3\)~\citep{rthree} estimates relative poses against selected reference frames and fuses them using predicted confidence. FastVGGT~\citep{fastvggt} reduces global-attention tokens, while InfiniteVGGT~\citep{infinitevggt} uses a rolling KV memory for causal streaming.

\paragraph{Test-Time Learning and Online Adaptation.}
Test-time updates retain scene context in compact states. TTT3R~\citep{ttt3r} derives confidence-guided updates of the recurrent state without additional training, while Mem3R~\citep{mem3r} combines an implicit fast-weight memory for camera tracking with an explicit token memory for geometric mapping. LoGeR~\citep{loger} combines fast weights with sliding-window attention for chunk-causal reconstruction. VGG-T\(^3\)~\citep{vggt3} and ZipMap~\citep{zipmap} fit feature associations in compact neural scene representations, and Scal3R~\citep{scal3r} synchronizes memory updates to share context across chunks.

In stereo and monocular depth estimation, L2A~\citep{l2a} learns an initialization and confidence weighting for unsupervised stereo adaptation; OMLA~\citep{omla} combines online feature alignment with meta-learning; and PointFix~\citep{pointfix} uses an auxiliary network during meta-training to improve initialization. For monocular video, CoMoDA~\citep{comoda} continually adapts depth and ego-motion networks with experience replay. For geometry foundation models, Test3R~\citep{test3r} optimizes visual prompts using agreement between reconstructions of overlapping image pairs. Free Geometry~\citep{freegeometry} adapts multi-view transformer LoRA parameters and camera tokens by matching partial-view features to a frozen full-view branch. Self-Geometry~\citep{selfgeometry} uses test-scene feature matches to impose multi-view and epipolar constraints through attention LoRA. TCO~\citep{tco} adapts the shared decoder with LoRA while keeping prediction heads fixed. VGGT-Align~\citep{vggtalign} complements geometric scale alignment with normalization-parameter adaptation under photometric, geometric, and temporal objectives. GPA-VGGT~\citep{gpavggt} uses self-supervised post-training on unlabeled video with photometric and cross-view geometric constraints.

\section{Mathematical Notation}
\label{sec:notation}

\Cref{tab:notation} lists the paper's notation and symbols.

\end{document}